\documentclass[11pt,letterpaper]{article}
\usepackage[T1]{fontenc}
\usepackage{lmodern}
\usepackage[margin=1in]{geometry}
\usepackage{amsmath,amssymb,amsthm}
\usepackage{graphicx,booktabs,xcolor}
\usepackage{microtype}
\usepackage{placeins}
\usepackage[font=small,labelfont=bf]{caption}
\usepackage[round,authoryear]{natbib}
\usepackage{xurl}
\usepackage[unicode,bookmarksopen=false]{hyperref}
\usepackage{bookmark}
\definecolor{LinkInk}{HTML}{134F63}
\hypersetup{
  pdftitle={When Do Attribution Graphs Recover Model Interactions? A Held-Out Audit for Feature Modules},
  pdfauthor={Ehsan Moradi},
  pdfkeywords={Explainable artificial intelligence, feature interactions, attribution graphs, Shapley values, functional ANOVA, model auditing},
  colorlinks=true,linkcolor=LinkInk,citecolor=LinkInk,urlcolor=LinkInk
}
\providecommand{\doi}[1]{\href{https://doi.org/#1}{\nolinkurl{doi.org/#1}}}
\definecolor{AuditInk}{HTML}{07585C}
\definecolor{AuditWash}{HTML}{B6DFDA}
\definecolor{TogetherBar}{HTML}{145866}
\definecolor{ApartBar}{HTML}{C58437}
\definecolor{OpenBar}{HTML}{DDE4E8}
\newcommand{\auditbest}[1]{{\color{AuditInk}\bfseries\boldmath #1}}
\newcommand{\recallcell}[2]{\begingroup
  \setlength{\fboxsep}{1.5pt}%
  \colorbox{AuditWash!#1!white}{\makebox[5.45em][c]{\strut #2}}\endgroup}
\newcommand{\barlabel}[2]{\textcolor{#1}{\rule{.7ex}{.7ex}}\,#2}
\newcommand{\pairbar}[3]{\mbox{%
  \textcolor{TogetherBar}{\rule{#1em}{.8ex}}%
  \textcolor{ApartBar}{\rule{#2em}{.8ex}}%
  \textcolor{OpenBar}{\rule{#3em}{.8ex}}}}
\newcommand{\auditgroup}[1]{\textbf{#1}}
\theoremstyle{plain}
\newtheorem{theorem}{Theorem}
\newtheorem{proposition}[theorem]{Proposition}
\newcommand{\E}{\mathbb{E}}
\newcommand{\Prb}{\mathbb{P}}
\newcommand{\Cov}{\operatorname{Cov}}

\title{\Large\bfseries When Do Attribution Graphs Recover Model Interactions?\\[.22em]
  \large A Held-Out Audit for Feature Modules}
\author{Ehsan Moradi\\[.3em]
  \normalsize Department of Computer Science, University of Calgary\\
  \normalsize Calgary, Alberta, Canada\\
  \small\href{mailto:e.moradi@ucalgary.ca}{\texttt{e.moradi@ucalgary.ca}}}
\date{}

\begin{document}
\maketitle
\begin{abstract}
When do feature attributions reveal which inputs a predictor uses together? Under a common product distribution for background and evaluation, the connected components of the positive covariance graph of exact marginal Shapley values identify the finest additive partition. Yet two predictors can have the same joint distribution of predictions and attributions observed without the corresponding inputs while their material interaction rates differ. We measure how often a four-prediction contrast exceeds a chosen magnitude among admissible queries. At a 2\% prevalence cutoff, rates of 2.25\% and 1.6875\% give the two predictors different feature groups. Simultaneous intervals establish which features belong together or apart across prevalence cutoffs. If an analyst needs to confirm just one proposed partition, we use independent queries to test its spanning trees and all pairs crossing its groups. In a controlled experiment, moving one weak edge to create a second route between groups raised exact recovery from 56.39\% to 80.23\% at fixed cost. With one route, 2,048 draws per pair and 0.5\% background prevalence, the one-sided audit recovered the partition with probability 99.994\%. The single-partition test confirmed it with probability 96.27\%, whereas simultaneous all-pairs intervals established it with probability 2.35\%. At 1\% background prevalence, both confirmation probabilities fell below $10^{-14}$. The value of testing one partition depends on how far the crossing rates lie below the cutoff.

\medskip
\noindent\textbf{Keywords}\enspace Explainable artificial intelligence, feature interactions, attribution graphs, Shapley values, functional ANOVA, model auditing
\end{abstract}

\section{Introduction}

Local feature attributions assign each input variable a share of a prediction \citep{lundberg2017,lundberg2020}. Across a set of predictions, two variables can receive similar credit for a simple reason. In a linear model of concrete strength, for example, two ingredients can receive credits that rise and fall together because their quantities covary across mixtures. Each ingredient still contributes a separate term to the prediction. Modules of Influence (MoI), introduced in \href{https://arxiv.org/abs/2510.27655v1}{the first version of this preprint (arXiv:2510.27655v1)}, builds an affinity graph from the columns of the attribution matrix and applies community detection to group features with similar credits. The concrete example illustrates the difficulty in interpreting such a group as an interaction in the fitted model.

We ask what evidence would justify placing two features in the same group or in separate groups. The answer depends on what the group represents. When the background and evaluation inputs follow the same product law, a positive covariance between exact marginal Shapley values identifies a shared term in the functional analysis of variance (ANOVA). An analyst may instead want to group features only when their joint effect is large enough and occurs often enough. We construct two predictors for which the entire distribution of predictions and attributions, observed without the corresponding inputs, is identical under the same product law. The two predictors give different groups under this frequency criterion.

An analyst with access to the fitted predictor can examine a proposed edge directly. We hold the other inputs fixed and evaluate the predictor at the four combinations of two values for each candidate feature. The mixed difference measures how much changing one feature alters the effect of changing the other. We count how often its magnitude exceeds a chosen threshold. When input constraints rule out some combinations, the analyst specifies an admissibility rule before confirmation. We report how often it admits a rectangle and give a lower confidence bound on the frequency of material responses among admitted rectangles. These bounds also determine which features can be connected by a path of certified edges.

An audit may return the correct groups even when it has sampled too few pairs to establish that they are separate. We distinguish two questions an analyst might ask after discovery. Which pairs can be placed together or apart over a range of prevalence cutoffs? Can one proposed partition be confirmed at a fixed cutoff? For the first question we derive a minimum admission count for excluding an edge and bound the cutoffs over which paths persist. For the second we test a spanning tree within each proposed group and every pair between groups on independent queries. We compare these procedures at equal cost and examine how moving one weak edge changes recovery while the distribution of edge frequencies stays fixed.

\section{Related work}\label{sec:related}

SHapley Additive exPlanations (SHAP) assign Shapley values to features by distributing coalition values among them \citep{lundberg2017}. How the game represents a missing feature matters when inputs are dependent, because marginal and conditional games can then assign different credits \citep{janzing2020,fumagalli2025}. \citet{nohara2022} use covariance between local Shapley values to choose features for joint display, a procedure they call feature packing. Such a display can summarize credits that vary together even when the model uses the features additively. \citet{konig2025} distinguish interactions from dependence in predictive importance. We ask what an edge between local credits identifies and which ambiguities can be resolved by querying the model. \citet{bilodeau2024} establish limitations of complete, linear attributions for behavioral questions and examine direct model evaluations. We consider both input-labelled observations on restricted support and the joint law of predictions and attributions without input labels on full product support.

\citet{hooker2004} uses functional ANOVA and variable interaction networks to recover additive structure in black-box functions. \citet{goda2019} gives a separability criterion for disjoint groups of variables and a Monte Carlo procedure for studying such decompositions. \citet{bogdanov2020} use four-query dependence measurements and graph components to learn variable partitions. Their objectives include approximating a function by a prescribed number of additive blocks and testing partitionability. We also query four function values and group variables by connectivity. We fix an effect size and ask how often the contrast exceeds it under an admissible query distribution. The number of groups follows from a prevalence cutoff. Even when the function has a single additive block, the prevalence graph may have several components. Our bounds describe which memberships and separations follow from a finite set of queries.

ArchDetect uses finite differences to identify interactions relative to inputs and references \citep{tsang2020}. iShap screens interaction edges and uses their connected components to narrow the search for a succinct explanation of an individual prediction \citep{xu2025}. We can select pairs from a cohort-level attribution graph or spend part of the query budget screening pairs directly. Differential grouping also tests variable pairs by changing coordinates of a black-box function. DG2 reuses predictions across pairs and uses a tolerance for floating-point error to identify nonseparability \citep{omidvar2017}. We compare a ranking based on shared evaluation points with independent confirmation at a common effect and prevalence threshold.

Diamond uses model-X knockoffs and an augmented fitted model to control the false discovery rate for non-additive interactions \citep{chen2025}. Our bounds quantify how often a material response occurs for each audited pair. They hold simultaneously across pairs, conditional on the fixed query distribution and with independent Monte Carlo draws within each pair. Predictions away from the observed support also motivate accumulated local effects \citep{apley2020}. For pairwise queries, we report how often all four inputs satisfy the admission rule alongside each edge decision. The finite difference, the ANOVA decomposition, and the simultaneous binomial bound are established tools. Their role here is to distinguish the population quantity behind an attribution edge from the response frequency that can be certified by queries. To confirm one proposed partition, we use the intersection--union principle \citep{berger1996}. Its application here depends on finding a set of edge conditions sufficient to certify the partition and fixing that set before confirmation.

\section{What an attribution graph measures}\label{sec:theory}

Let $N=\{1,\ldots,d\}$ and $f$ be a fixed scalar predictor. Write $\phi_i(x)$ for the local Shapley attribution of feature $i$ in the marginal game
\begin{equation}\label{eq:game}
v_x(S)=\E_{Z\sim\mu}\big[f(x_S,Z_{-S})\big], \qquad S\subseteq N.
\end{equation}
Here $\mu$ specifies the background distribution. The evaluation distribution specifies where the attribution vectors $\phi(X)$ are observed. A MoI graph can weight its edges by a similarity of the signed or absolute attribution columns. We study signed covariance because it has a direct variance interpretation under a product law.

\begin{proposition}[Attribution-only non-identifiability]\label{prop:nonident}
The joint law of the exact marginal Shapley attributions can be identical for an additive model and a model with a genuine interaction, even when both use the same product background.
\end{proposition}
\begin{proof}
Take the background to be a pair of independent uniform signs in $\{-1,1\}$. In the first model let $f_A(x)=x_1+x_2$ and evaluate at $(X_1,X_2)=(Z,Z)$ for a uniform sign $Z$. The attributions are $(Z,Z)$. In the second model let $f_B(x)=2x_1x_2$ and evaluate at two independent uniform signs. The singleton coalition values are zero and the attributions are $(X_1X_2,X_1X_2)$. Since $X_1X_2$ is a uniform sign, these vectors have the same law. The first mixed difference vanishes identically and the second is nonzero on a rectangle with both coordinates changed.
\end{proof}

The two examples have different covariate laws, so a reader who also sees the inputs can distinguish their sampling designs. A stronger ambiguity arises when observed inputs occupy only part of the product space. Let the background be uniform on $\{1,2,3,4\}^2$ and evaluate both models at $(Z,Z)$ with $Z$ uniform on the four levels. Define $u=(1,-1,0,0)$ and $v=(0,0,1,-1)$ as functions of a level. To any additive model $g$, add $h(x)=\gamma u(x_1)v(x_2)$ for $\gamma\ne0$. Both factors are centered, so their product contributes $h(x)/2$ to each attribution. On the observed diagonal $h=0$. Consequently the covariates, predictions, baseline, and both marginal attributions agree pointwise for $g$ and $g+h$. Yet the mixed difference of $h$ using levels $(1,2)$ for the first feature and $(3,4)$ for the second is $4\gamma$. Identifying that interaction requires information about model behavior outside the observed support.

The same construction gives a finite-sample limitation even with full support. Give both models the common evaluation law $(1-\epsilon)P_{\mathrm{diag}}+\epsilon\mu$, where $P_{\mathrm{diag}}$ is uniform on the diagonal, $\mu$ is uniform on the 16 cells and $0<\epsilon\leq1$. Keep $\mu$ as the attribution background. Exactly four cells have $h\ne0$. Their total probability is $\epsilon/4$. With equal prior probabilities for these two specified models and $n$ independent observational records $(X,f(X),\phi(X))$, the minimum probability of misclassification is $\tfrac12(1-\epsilon/4)^n$. One observation in a distinguishing cell identifies the model. On its complement the likelihoods coincide, so even the optimal decision errs with conditional probability one half. An analyst free to query a chosen off-diagonal cell has a different information set.

\begin{theorem}[Covariance under a matched product law]\label{thm:cov}
Let $X\sim\mu=\bigotimes_{k\in N}\mu_k$, let $f\in L^2(\mu)$, and use $\mu$ in \eqref{eq:game}. Let $f_S$ be the orthogonal functional ANOVA component on $S$, with $\sigma_S^2=\E[f_S(X_S)^2]$ for nonempty $S$. For $i\ne j$,
\begin{equation}\label{eq:cov}
\Cov\big(\phi_i(X),\phi_j(X)\big)
=\sum_{S\supseteq\{i,j\}}\frac{\sigma_S^2}{|S|^2}.
\end{equation}
In particular, covariance is positive precisely when some nonzero ANOVA term contains both $i$ and $j$.
\end{theorem}
\begin{proof}
Each $f_T$ has mean zero along any argument in $T$. Integrating missing coordinates in \eqref{eq:game} leaves exactly $f_\varnothing+\sum_{T\subseteq S,\,T\ne\varnothing}f_T(x_T)$. The Shapley value splits each term evenly among the members of $T$: in a uniformly random feature order the term enters when its last member arrives. Thus $\phi_i(x)=\sum_{T\ni i}f_T(x_T)/|T|$. The covariance of the two sums retains only common terms by orthogonality, which gives \eqref{eq:cov}.
\end{proof}

\citet{hiabu2023} give the reciprocal-order expansion of interventional SHAP used in the proof. It also follows from the established correspondence between Shapley values and functional ANOVA \citep{owen2013,fumagalli2025}. \href{https://doi.org/10.48550/arXiv.2208.09970}{Herren and Hahn's 2022 preprint} also develops this connection for SHAP. Taking the covariance gives \eqref{eq:cov}. Each shared term contributes a nonnegative amount, whatever the direction of its local effect. Cosine similarity between attribution magnitudes behaves differently even for independent inputs. In an additive model with two independent features and nonzero absolute main effects, the population numerator is the product of two positive means. The features can therefore have positive affinity. Dependent evaluation inputs can also produce nonzero signed covariance for an additive $f$. In a linear model with a centered product background, this covariance is $\beta_i\beta_j\Cov(X_i,X_j)$.

There is also a direct link to model queries. Draw $a,a'$ from $\mu_i$, $b,b'$ from $\mu_j$, and the context $c$ from the joint law of the remaining features, with the four replacements and the context mutually independent. Define
\begin{equation}\label{eq:delta}
D_{ij}=f(a,b,c)-f(a',b,c)-f(a,b',c)+f(a',b',c).
\end{equation}
Under a product law $\E[D_{ij}^2]/4$ equals the sum $\sum_{S\supseteq\{i,j\}}\sigma_S^2$, the pair's superset importance \citep{owen2013,borgonovo2022}. One way to see the factor of four is to apply the difference separately along each coordinate to the centered ANOVA terms. The squared norm doubles along each coordinate, and transformed terms remain orthogonal. For a model with interactions of order at most two, the covariance in \eqref{eq:cov} is one quarter of this superset importance. In general, the ratio of covariance to nonzero superset importance lies between $1/d^2$ and $1/4$. Thus even in the favorable product setting, weak covariances may reflect dilution of higher-order terms.

Under the assumptions of Theorem~\ref{thm:cov}, the connected components of the population graph of positive covariances form the finest partition over which $f$ decomposes additively, up to equality $\mu$-almost surely, in accord with the separability criterion of \citet{goda2019}. Each nonzero ANOVA term connects every pair of features it contains, so the whole term lies in one component. Conversely, uniqueness of the ANOVA decomposition requires any additive partition to keep the features of each such term in one block. The graph therefore identifies the additive blocks, although several distinct sets of higher-order terms can produce the same pairwise edges.

Theorem~\ref{thm:cov} concerns a population covariance. Even when that covariance is zero, the absolute sample covariance used to rank pairs can be positive. The theorem supplies neither a sample cutoff nor a finite-sample graph recovery guarantee. Under the matched product law and the independent ungated probes above, \eqref{eq:cov} and the identity for $\E[D_{ij}^2]$ imply that positive covariance is equivalent to $\Prb(|D_{ij}|>0)>0$. Requiring a material effect changes the target. For a cutoff $\tau>0$, let $f(x)=\varepsilon x_i x_j$ on independent uniform inputs in $[-1,1]$, with $0<4\varepsilon\leq\tau$. The covariance is positive, yet $|D_{ij}|\leq4\varepsilon$ on every rectangle. Under these product probes a positive threshold can remove a structural edge. A mixed difference that is nonzero with positive probability under these probes still requires a shared ANOVA term. An exceptional input of probability zero cannot by itself establish such a term. Real-data audits below use their own empirical query distributions.

\begin{proposition}[A common attribution law with different prevalence graphs]\label{prop:matched}
Even with the same full-support product law for evaluation, background and independent replacements, the joint distribution of predictions and exact marginal attributions without input labels need not determine whether $\Prb(|D_{12}|>3)>0.02$.
\end{proposition}
\begin{proof}
Take independent $X,Y$ with $\Prb(X=0)=0.7$, $\Prb(X=i)=0.075$ for $i=1,\ldots,4$, and $Y$ uniform on $\{1,\ldots,4\}$. Let $u=(1,1,-1,-1)$ and $v=(1,-1,1,-1)$. Both response tables vanish at $X=0$. Their remaining rows, listed in order, are
\[
 H_A:\ (u,u,-u,-u),\qquad H_B:\ (u,-u,v,-v).
\]
Set $f_j=60\mathbf{1}\{X>0\}+H_j(X,Y)$ for $j=A,B$. Each table has zero weighted row and column means. The baseline is 18. Each feature receives half the interaction, giving
\[
 \phi_X=60(\mathbf{1}\{X>0\}-0.3)+H_j/2,\qquad \phi_Y=H_j/2.
\]
For either predictor the triple $(f_j,\phi_X,\phi_Y)$ takes the values
$(0,-18,0)$, $(61,42.5,0.5)$ and $(59,41.5,-0.5)$ with probabilities $0.70$, $0.15$ and $0.15$.

The main effect cancels in the mixed difference. A magnitude above three requires two nonzero rows, an event of probability $0.3^2$, and a contrast of magnitude four. Conditional on these rows, table $A$ draws opposite row vectors with probability $1/2$. The two columns then give opposite signs with probability $1/2$. In table $B$ the rows are opposite with probability $1/4$ and orthogonal with probability $1/2$. For orthogonal rows the four column differences are $2,-2,0,0$ in some order, so two draws differ by four in magnitude with probability $1/8$. Equal rows contribute zero. The two rates are therefore
\[
 p_A=0.3^2/4=0.0225,\qquad
 p_B=0.3^2\big[(1/4)(1/2)+(1/2)(1/8)\big]=0.016875.
\]
Both predictions have variance $60^2(0.3)(0.7)+0.3=756.3$. Scaling the effect threshold to $0.10$ times the population standard deviation leaves it between two and four, giving the same rates.
\end{proof}

Both predictors have a structural interaction, as Theorem~\ref{thm:cov} implies. The joint distributions including the inputs differ, although one observation in a cell where the tables agree cannot distinguish the two predictors. The example isolates information lost when only the distribution of credits and predictions is retained. \href{https://github.com/Ehsan486/Graphs-Recover-Mode/blob/355b0a408aa00c28cf8d509a338fac8b36a6ec46/repro/module_evidence.py}{The accompanying code} enumerates the joint laws and all replacement draws with rational arithmetic.

For a bounded mixed difference, the same identities give a quantitative comparison. Suppose the matched product law and ungated sampling still apply, $|D_{ij}|\leq B$ almost surely, and $0<\tau<B$. Write $C_{ij}=\Cov(\phi_i,\phi_j)$ and $p=\Prb(|D_{ij}|>\tau)$. Then
\begin{equation}\label{eq:bridge}
\frac{\max\{0,16C_{ij}-\tau^2\}}{B^2-\tau^2}
\ \leq\ p\ \leq\
\min\!\left\{1,\frac{4d^2 C_{ij}}{\tau^2}\right\}.
\end{equation}
Indeed, $16C_{ij}\leq\E[D_{ij}^2]\leq4d^2 C_{ij}$ by the order weights in \eqref{eq:cov}. Splitting the second moment at $\tau$ gives $\tau^2p\leq\E[D_{ij}^2]\leq\tau^2+(B^2-\tau^2)p$. Combining the inequalities proves \eqref{eq:bridge}. A predictor with range of width $R$ admits the bound $B=2R$. When the lower bound exceeds the chosen prevalence cutoff, the pair meets that cutoff in the population. The bounds can be wide and require the population covariance. A finite-sample ranking alone cannot establish that a pair qualifies. If the largest interaction order is $s$, the upper coefficient $4d^2$ reduces to $4s^2$. For a bounded example, take independent fair signs and $f=X_iX_j$ with $\tau=1$. Then $C_{ij}=1/4$, $B=4$ and the lower bound is $1/5$, which clears a 2\% cutoff. The exact rate is $1/4$. Adding 28 independent unused signs leaves the bound decisive for all 435 pairs at the 2\% cutoff. The active pair clears it, and each inactive pair has upper bound zero. This example uses known population covariance.

\section{A held-out audit of graph edges}\label{sec:audit}

\subsection{Candidate selection and query design}

We fix the predictor and rank candidate pairs on discovery data. The ranking can use attribution affinity, an interaction explainer, or a pilot run of the four-prediction contrast. The budget determines how many pairs proceed to confirmation. A full audit tests every pair and provides a reference for measuring losses from screening. Conditional on the fixed audit inputs and policy, we draw confirmation queries independently of the data and randomness used for ranking. The ranking uses neither the confirmation predictions nor their summaries.

The confirmation distribution $Q_{ij}$ specifies the joint distribution of the context $c$ and the two values for each feature. Within each pair, we draw complete rectangles independently and identically for a fixed number of proposals. Their coordinates may be dependent within one rectangle. For real-data experiments we sample the context from an audit row and each of $a,a',b,b'$ independently from its feature's empirical marginal on the audit split, with replacement. We optionally require that all four corners satisfy a prespecified admissibility rule $A_{ij}$. The ungated audit takes $A_{ij}=1$. Given a material effect threshold $\tau>0$ and a prevalence threshold $p_0$, the targets are
\begin{equation}\label{eq:target}
q_{ij}=\Prb_{Q_{ij}}(A_{ij}=1),\qquad
p_{ij}=\Prb_{Q_{ij}}(|D_{ij}|>\tau\mid A_{ij}=1).
\end{equation}
We report $q_{ij}$ alongside $p_{ij}$ because a pair can show frequent material responses among the few proposals the rule admits. If $q_{ij}=0$, the conditional probability is undefined. If the observed admitted count is zero, we make no decision about the pair. Taking the absolute difference counts responses in either direction. Averaging signed differences could conceal a large interaction whose direction changes across contexts. Let $C$ denote a change in both proposed levels and $E=\{|D_{ij}|>\tau\}$. Since $E$ requires $C$, $p_{ij}=\Prb(C\mid A_{ij})\Prb(E\mid A_{ij},C)$ when both factors are defined, writing $A_{ij}$ for admission. The frequency among admitted proposals measures the yield of the query policy. Conditioning further on $C$ measures how often a feasible change elicits a response. We report both for discrete inputs.

\subsection{Simultaneous evidence and modules}

For each candidate pair, record the number $n_{ij}$ of admitted draws and the number $k_{ij}$ among them with $|D_{ij}|>\tau$. Conditional on $n_{ij}$ and the fixed audit distribution, $k_{ij}$ is binomial with probability $p_{ij}$. For a fixed family of $M$ comparisons, use the one-sided Clopper--Pearson bound \citep{clopper1934},
\begin{equation}\label{eq:lower}
L_{ij}=\begin{cases}
0,& k_{ij}=0,\\
\operatorname{Beta}^{-1}(\alpha/M;k_{ij},n_{ij}-k_{ij}+1),& k_{ij}>0.
\end{cases}
\end{equation}
Certify an edge when $L_{ij}>p_0$. Each pair bound has failure probability at most $\alpha/M$ conditional on the fixed policy. The union bound therefore gives probability at least $1-\alpha$ that every certified edge has $p_{ij}>p_0$. Probe samples may be shared across pairs, as the argument uses no cross-pair independence. We set $M=\binom{d}{2}$ even when screening selects a smaller family so the full and screened graphs use the same decision for a given pair. We fix the predictor, effect threshold $\tau$, query law, gate and comparison family independently of confirmation. Changing any of the first four can change the response probabilities, so simultaneous claims across these analyses require additional control. Varying only $p_0$ compares the same probabilities with different cutoffs. The same bounds apply to all such cutoffs on one coverage event. The bounds condition on the empirical distribution of the held-out rows. Repeated sampling from those rows gives Monte Carlo replicates, even in the chronological datasets. It does not create new independent observations of the underlying process.

We define an audited module as a connected component of the certified graph, with isolated vertices retained. On the simultaneous coverage event, every certified path also belongs to the population graph defined by $p_{ij}>p_0$ with $q_{ij}>0$. Each certified component therefore lies within one population component. Screening, low admission, or infrequent effects can split a population component, so a singleton may still have unresolved relationships.

To ask which features the data can place apart, we use two-sided Clopper--Pearson intervals with tail probability $0.025/M$ for each of the $M$ pairs, giving simultaneous coverage of at least 95\% within a fit. Let $G_-$ contain the edges whose lower limit exceeds $p_0$. To form $G_+$, add every unresolved pair, including pairs with zero admissions. We exclude a pair from $G_+$ only if its upper limit is strictly below $p_0$. Both graphs include every feature. On the coverage event, $G_-\subseteq G_\star\subseteq G_+$ for the population prevalence graph $G_\star$. If $c(G)$ counts connected components, then $c(G_+)\leq c(G_\star)\leq c(G_-)$. A connected $G_-$ establishes one population component. Distinct components of $G_+$ establish separation even if edges within them remain uncertain. We call a pair together if a path in $G_-$ connects it and apart if no path in $G_+$ connects it. The remaining memberships are unresolved. The bounds certify an exact partition when both graphs have the same components. We use the graph of one-sided positives to measure recovery and the two-sided graphs to assess what the intervals establish. The one-sided and two-sided procedures each have their stated coverage separately. We make no joint 95\% claim across the two procedures.

\begin{proposition}[Feasibility of separation]\label{prop:floor}
For the two-sided rule above and $0<p_0<1$, define
\begin{equation}\label{eq:minimum}
 n_{\min}=1+\left\lfloor\frac{\log(0.025/M)}{\log(1-p_0)}\right\rfloor .
\end{equation}
Let $F$ contain every vertex and every pair with $n_{ij}<n_{\min}$, counting untested pairs as zero. For every outcome of the admitted draws, $F\subseteq G_+$ and $c(G_+)\leq c(F)$. A connected $F$ precludes establishing any separation with this procedure.
\end{proposition}
\begin{proof}
For $n>0$ the smallest possible upper endpoint occurs at zero hits and equals $1-(0.025/M)^{1/n}$. It falls strictly below $p_0$ exactly when $(1-p_0)^n<0.025/M$. The first integer satisfying this inequality is \eqref{eq:minimum}. At zero admissions we retain the pair. Adding edges cannot increase the component count.
\end{proof}

This restriction concerns the evidence available to the procedure. A path in $F$ need not be a population path. Conversely, a split that passes the count check in Proposition~\ref{prop:floor} may still lack sufficient evidence once hits are observed.

\paragraph{Sensitivity to the prevalence cutoff.}
For edge weights $w$, define the connection level of two distinct vertices by
\[
 b_{ij}(w)=\max_{P:i\leadsto j}\ \min_{e\in P}w_e .
\]
With the strict edge rule the pair is connected exactly for $p_0<b_{ij}(p)$. Give a pair with zero admission probability graph weight zero and a pair without observations interval $[0,1]$. Write $\ell,u$ for the two-sided endpoints. Monotonicity gives $b_{ij}(\ell)\leq b_{ij}(p)\leq b_{ij}(u)$ simultaneously for all pairs. We retain equality at the upper endpoint as unresolved under our conservative exclusion rule. A maximum spanning tree gives the connection levels along its paths, the similarity version of single linkage \citep{gower1969}. Indeed, removing the weakest edge on a tree path defines a cut across which no heavier edge can pass, since exchanging the edges would improve the tree. The lightest edge in the whole tree gives the level for connectivity of all vertices. Two such trees suffice for the lower and upper bounds without additional queries.

\subsection{Confirming a single proposed partition}\label{sec:single}
Suppose the analyst wants to report one partition at a fixed $p_0$ and can abstain if the evidence is insufficient. Use discovery data to choose a partition $\mathcal P$ of all vertices and a spanning tree in each proposed group with at least two vertices. Denote the union of the tree edges by $T$ and the set of all pairs between different groups by $B$. Fix the partition, trees, cutoff, query laws and confirmation design before drawing fresh observations. Here every tested pair has positive admission probability. A required test with no admissions fails to pass.

For a pair $e$ with $n_e$ admissions and $k_e$ hits let $Z_e\sim\operatorname{Bin}(n_e,p_0)$. For each $e\in T$ require $\Prb(Z_e\geq k_e)<\alpha$, testing $p_e\leq p_0$. For each $e\in B$ require $\Prb(Z_e\leq k_e)<\alpha$, testing $p_e\geq p_0$. We include equality in the null hypothesis for crossing pairs, so confirmation requires evidence that each crossing rate is strictly below $p_0$. Declare $\mathcal P$ only if every requirement passes. Otherwise abstain. No other within-group pairs need to pass.

\begin{proposition}[Error control for one partition]\label{prop:single}
Under the fixed-proposal sampling model of Section~\ref{sec:audit}, suppose the confirmation tests are valid conditionally on discovery. For every vector of pair rates the probability of declaring an incorrect partition is at most $\alpha$, both conditionally on discovery and unconditionally.
\end{proposition}
\begin{proof}
Condition on discovery. If $\mathcal P$ splits a true connected component, a true path must cross a proposed boundary. At least one pair in $B$ then has $p_e>p_0$. If a proposed group contains vertices in distinct true components, its tree path between them includes an edge with $p_e\leq p_0$. Every wrong partition has at least one of these defects. Thus at least one required test has a true null. Select any such test using the fixed partition, trees and population rates alone. A declaration requires that test to reject, an event of conditional probability at most $\alpha$ by the binomial tail bound. This argument needs no independence across tests. Averaging over discovery proves the unconditional claim.
\end{proof}

The error probability is measured over all runs, including those ending in abstention. It does not bound the error fraction among declarations alone. The analyst cannot use the same confirmation outcomes to try other partitions, replace failed tree edges or choose another cutoff under this guarantee. After abstention, individual tests that passed do not supply simultaneous pairwise conclusions. The interval procedure retains that information even when it cannot resolve the whole partition.

\subsection{Query cost and the limits of certification}

Power can be low even when a pair meets the prevalence criterion. With 435 comparisons, 512 admitted probes, $\alpha=0.05$ and $p_0=0.02$, the smallest certifying count is 25. At true per-probe rates of 0.03 and 0.05, the exact binomial probabilities of observing at least 25 hits are 0.013 and 0.577, respectively. The difference matters when interpreting an uncertified pair. A missing edge can reflect limited evidence even when its true rate exceeds $p_0$. With $m$ proposals and admission probability $q$, the unconditional power averages the exact binomial tail at each admitted count $n$ over $n\sim\operatorname{Bin}(m,q)$. This accounts for the loss of precision from rejected proposals even when the conditional response rate stays fixed.

For $d$ features, $B$ candidate pairs and $m$ probes per pair, confirmation requires at most $4mB$ scalar predictions. Screening has a separate cost. Computing a dense affinity matrix can cost $O(nd^2)$ for $n$ explanation rows, and a query pilot evaluates all pairs. We report prediction counts and elapsed time separately.

The count in \eqref{eq:minimum} is specific to the interval rule. We next give a separate limitation for a model in which the only observation obtained at each step is an independent binary response from a chosen pair. This is a partition identification problem with adaptive sampling \citep{juneja2019}.

\begin{proposition}[Independent binary queries]\label{prop:cost}
Consider a procedure with a bounded query budget that may abstain. Its decisions use only its history of selected pairs, their independent binary responses and independent randomization. Suppose it has probability at most $\delta$ of declaring an incorrect exact partition at every vector of pair rates. Let $e$ cross two components of the true graph. Assume alternatives obtained by changing only $p_e$ to values arbitrarily close to $p_0$ from above are allowed. At $p_e=p_0$ the probability of declaring the true partition is at most $\delta$. For $0<p_e<p_0$, declaring it with probability at least $\gamma>\delta$, where $0<\delta<\gamma<1$, requires
\begin{equation}\label{eq:cost}
 \E_p[N_e]\,\mathrm{kl}(p_e,p_0)\geq\mathrm{kl}(\gamma,\delta),
\end{equation}
where $N_e$ counts observations of $e$ and $\mathrm{kl}(x,y)=x\log(x/y)+(1-x)\log((1-x)/(1-y))$.
\end{proposition}
\begin{proof}
Let $A$ denote declaration of the original partition. Raising the rate of $e$ to $r>p_0$ merges two components, so $\Prb_r(A)\leq\delta$. Under a bounded budget, the probability of $A$ is continuous in the changed rate by summation over finite histories, including randomized choices through their conditional probabilities. Taking $r\downarrow p_0$ proves the boundary claim. Below the cutoff, the change-of-measure inequality of \citet{kaufmann2016} (Lemma~1) gives
\[
 \E_p[N_e]\,\mathrm{kl}(p_e,r)
 \geq \mathrm{kl}\big(\Prb_p(A),\Prb_r(A)\big)
 \geq \mathrm{kl}(\gamma,\delta).
\]
Only draws of $e$ contribute to the expected log likelihood ratio. The second inequality uses monotonicity for the ordered probabilities. Taking the same limit gives \eqref{eq:cost}.
\end{proof}

One can sum \eqref{eq:cost} over distinct crossing pairs. The argument allows adaptive choice of the next pair, but does not cover access to the full prediction values, shared information across pairs, or structural constraints that rule out the alternatives.

\section{Evaluation design}\label{sec:design}

\subsection{Synthetic models with known interaction structure}

We generate 30 features in six Gaussian blocks of five. Within each block the correlation is $\rho\in\{0,0.5,0.9\}$ and different blocks are independent. In each of 24 seeds we randomize the dependence blocks and interaction modules independently. There are four model designs. Every design contains 30 signed linear terms with absolute coefficients uniformly drawn in $[0.4,1.4]$. The additive control contains these terms alone. The pairwise design adds three adjacent products along each of five four-feature chains. The third-order design uses two overlapping triple products on each of the same five groups. The rare design replaces each factor in these triple products with $\mathbb{1}\{x>\Phi^{-1}(0.9)\}-0.1$, where $\Phi$ is the standard normal distribution function. Each nonlinear term has a random sign and coefficient magnitude in $[0.75,1.25]$. Ten features occur only as main effects. The structural edge set contains every pair that occurs within a planted product. Thus the pairwise design has 15 edges and the third-order designs have 25. Module labels come from connected components of this structural graph.

For each seed and setting, we compute exact local marginal Shapley values on 800 discovery rows using independent standard normal marginals as the background. Each product term splits equally among its variables. The known synthetic game also lets us compute exact pairwise Shapley interaction values using the off-diagonal convention of \citet{lundberg2020}, giving the screen access to exact interaction scores. We draw 512 fresh rectangles per confirmed pair using independent standard normal replacements and contexts from the corresponding Gaussian blocks. All rectangles are admitted. We compute the contrasts analytically and check them against direct model evaluations for every pair on 16 draws from the first seed in each setting. We set $\tau$ to 0.10 times the standard deviation of the discovery predictions and use $\alpha=0.05$ and $p_0=0.02$. We use these effect and prevalence cutoffs as operational definitions for comparing methods. They have no external calibration to a scientifically important change in a particular application. Scaling by the discovery prediction standard deviation also makes the absolute effect cutoff specific to each fitted model.

\subsection{Baselines and budget}

We rank pairs by absolute input correlation, cosine similarity of absolute attributions, absolute covariance of signed attributions, mean absolute Shapley interaction values, or a uniformly random order. A query pilot uses 24 rectangle draws per pair in simulation and 48 on the real data. It ranks pairs by the number of threshold exceedances divided by the number of admitted probes. On the real datasets we add five to the denominator to give less weight to estimates based on few admitted probes. The pilot uses separate draws from confirmation and draws only from discovery rows on the real datasets.

We also adapt the coalition screen in Appendix C of \citet{xu2025} to the same global ranking task. For each randomly chosen discovery anchor, we evaluate 256 independently sampled coalitions at background draws. We compute the absolute standardized four-cell contrast for each pair based on its inclusion indicators, using separate variance estimates in the four cells. We average these scores across anchors. This comparison uses the local interaction statistic from iShap. The original iShap partition search and its local explanation objective are outside this benchmark.

Both query-based screens receive the same prediction allowance. The coalition screen uses only complete 256-query batches. We deduct the screening allowance before calculating how many pairs can receive a full set of confirmation probes. We round each budget of 5\%, 10\%, 20\%, or 50\% up to a whole number of pair allotments. At the problem sizes studied here, the pilot can consume the entire 5\% budget. The budget covers model queries. Computing attributions incurs an additional cost, which can be greater for TreeSHAP interactions than for ordinary attributions.

We added an all-pairs baseline in a retrospective budget analysis. It spends no queries on ranking. For an allowance of $T$ rectangles and $M$ pairs, each pair receives $\lfloor T/M\rfloor$ proposals, and a seeded permutation assigns one extra to each of the remaining $T\bmod M$ slots. The allocation uses neither labels nor responses. We examine both the rounded nominal allowance and the actual number of rectangles spent by the query pilot plus its confirmations. The latter comparison matches scalar prediction counts exactly. Each pair uses a prefix of its original confirmation draws, with the same gate, effect threshold and correction over $M$ pairs. For the gated regression comparison at the nominal 20\% budget, we repeated the full reference audit with 1,024 fresh proposals per pair. The original pilot and uniform graphs were fixed before this second set of queries. We later compared a broader pilot with the same reference as an exploratory sensitivity analysis. The model, data split, threshold and gate were the same. In simulation, query counts represent the four predictions a black-box implementation would need. The synthetic contrasts are evaluated analytically. For the strong-design comparison we retained the pilot ranks, tie breaks and confirmation draws and changed the shortlist from 23 pairs at depth 512 to 46 at depth 256. We also compared signed and absolute covariance at the same confirmation budget. A query-only comparator evaluated one base point, 30 single replacements and 435 double replacements for each of eight discovery anchors, using independent normal replacement values. Mean absolute mixed differences ranked the pairs. This uses DG2's idea of sharing corners. We used neither its roundoff test nor its original grouping decisions. Its ranking cost was $8(1+30+435)=3{,}728$ distinct scalar inputs almost surely. The remaining allowance funded 462 or 463 independent confirmation draws for each of its top 46 pairs.

For synthetic models we assess recovery of planted edges and compare connected components to the planted partition using the adjusted Rand index (ARI) and the $F_1$ score on co-assigned feature pairs. All-singleton predictions against all-singleton truth receive $F_1=1$. We include an attribution-only MoI variant with magnitude cosine, a mutual 10-nearest-neighbor graph, symmetric degree normalization and Louvain community detection \citep{blondel2008}. This is a fixed reconstruction of the graph recipe and uses Louvain in place of the example's Leiden default. Each cell has 24 seed replicates. The same seed indices recur across designs, correlations and screens, so the 288 configurations do not supply 288 independent draws for between-condition inference. Confidence intervals in the screening table are descriptive 95\% $t$ intervals across seeds, separate from the formal confidence bounds for audited edges.

\subsection{A controlled test at the prevalence cutoff}\label{sec:boundarydesign}

We fixed the allocations before running a new simulation with known prevalence on both sides of $p_0=0.02$. For 30 independent fair signs let $f(x;H)=\sum_{i<j}H_{ij}x_ix_j$. Each $H_{ij}$ is an external binary context held fixed throughout a rectangle and sampled independently of the signs and of the other contexts. Only the 30 sign coordinates are graph vertices. With $\tau=1$, the pair's contrast has magnitude four exactly when its context is active and both signs change. Its ungated prevalence is consequently $\Prb(H_{ij}=1)/4$. Four edges of prevalence $0.25$ form the paths $1$--$2$--$3$ and $4$--$5$--$6$. The bridge $(3,4)$ has prevalence 0.015, 0.020, 0.030 or 0.050. The other 430 pairs sit exactly at the null boundary, giving familywise errors an opportunity to occur. Structural terms exist for these pairs even though they fall outside the prevalence graph.

The first three gates admit each proposal independently with probability $q=1$, $0.5$ or $0.1$. A fourth gate also admits half the proposals but favors the active bridge context. Writing $r=\Prb(H_{34}=1)$, it accepts all active contexts and a fraction $(0.5-r)/(1-r)$ of inactive ones. This doubles the bridge's admitted response rate and leaves the other pair rates unchanged. Each pair receives independently sampled rectangles. We simulate their exact count distribution by drawing $N\sim\operatorname{Bin}(m,q)$ admissions and $K\mid N\sim\operatorname{Bin}(N,p)$ material responses. We share confirmation prefixes across strategies to make paired comparisons. Discovery counts and tie breaks are independent of confirmation.

Each of the 16 gate-by-rate cells has 4,096 independent repetitions of the same specified topology. Uniform allocation spends 22,216 proposals. The pilot spends $24\times435$ proposals on discovery, ranks by hits divided by admissions plus five, and spends the remaining 11,776 on 23, 46, 92, 184 or 368 finalists at respective depths 512, 256, 128, 64 or 32. A full 512-proposal audit costs 222,720 proposals. The principal test uses the family of 435 pairs throughout. A sensitivity analysis gives independently shortlisted pairs the correction for the size of that shortlist. We record selection, certification of the focal bridge, any false certification in the graph, and exact recovery of its connected components including isolated vertices. \href{https://github.com/Ehsan486/Graphs-Recover-Mode/blob/355b0a408aa00c28cf8d509a338fac8b36a6ec46/repro/results/boundary.csv}{The simulation archive} gives all allocations, exact fixed-depth probabilities and paired counts in 32 independent batches per cell.

\subsection{Changing the position of a weak edge}\label{sec:rewire}
We next ask how much recovery depends on the bridge being the only qualifying route between the two paths. This separate calculation uses six qualifying edges and a full ungated audit. We keep the four 25\% edges and assign 5\% to $(3,4)$ and one other pair. We place that pair at $(1,3)$ within the first path or at $(2,5)$ across the paths. Both layouts have the same target partition. A control places both weak edges within paths, at $(1,3)$ and $(4,6)$, leaving the groups separate. The other 429 rates are all $b\in\{0.005,0.01,0.02\}$. We use $n\in\{512,1024,2048,4096\}$ proposals on every pair with independent counts and $M=435$.

Let $s$ and $t$ be the minimum hit counts for a one-sided positive decision and a two-sided definite edge, respectively. Let $h$ be the maximum count that excludes an edge under the two-sided rule. Write $W(k)$ for the probability that all true components are internally connected using pairs with at least $k$ hits. For $J$ pairs crossing true components and $K\sim\operatorname{Bin}(n,b)$, independence gives
\begin{align}
 \Prb(\text{correct one-sided partition})&=W(s)\Prb(K<s)^J,\nonumber\\
 \Prb(\text{correct two-sided certificate})&=W(t)\Prb(K\leq h)^J.\label{eq:topology}
\end{align}
The first event requires no selected crossing edge. The second requires that every crossing edge be excluded. To calculate internal connectivity we sum over the possible components of a fixed vertex in each true block. For a proper subset containing that vertex, multiply its internal connectivity probability by the probability that every edge leaving the subset within the block fails the count test. Subtracting the sum from one gives the connectivity probability recursively, starting at one for a singleton. We checked the calculation by enumerating all $2^{15}$ graphs on the first six vertices. \href{https://github.com/Ehsan486/Graphs-Recover-Mode/blob/355b0a408aa00c28cf8d509a338fac8b36a6ec46/repro/results/topology.csv}{The topology analysis} reports all 36 settings.

\paragraph{A comparison at fixed total cost.}
For each layout at $n=2048$ we also evaluate the test in Section~\ref{sec:single} under Proposition~\ref{prop:single}. This is a retrospective comparison using 512 discovery draws and 1,536 independent confirmation draws per pair. All draws are admitted. Select discovery edges with more than 2\% hits, hence at least 11. The proposed groups are their connected components. Process selected pairs in lexicographic order of their vertex indices, adding a pair to the forest only if its endpoints are still disconnected. With $\alpha=0.05$, confirmation requires at least 41 hits on each tree edge and at most 21 on each crossing pair. We charge all 2,048 draws on all 435 pairs, including unused within-group observations.

To compute the probability of a correct declaration, let $\mathcal D$ contain the internal discovery graphs connecting each true group. For $D\in\mathcal D$, let $w(D)$ be its probability on within-group pairs only, $T(D)$ its selected forest and $a_e$ the probability that edge $e$ reaches 41 confirmation hits. With $F_{m,p}(k)=\Prb\{\operatorname{Bin}(m,p)\leq k\}$, independence in this experiment gives
\begin{equation}\label{eq:singlepower}
 \left[F_{512,b}(10) F_{1536,b}(21)\right]^J
 \sum_{D\in\mathcal D} w(D)\prod_{e\in T(D)} a_e .
\end{equation}
Every crossing pair must be absent at discovery and pass confirmation. Within each true group, discovery must connect the group and the selected tree must pass. We enumerate the internal graphs and check the sum independently by enumerating possible spanning trees. \href{https://github.com/Ehsan486/Graphs-Recover-Mode/blob/355b0a408aa00c28cf8d509a338fac8b36a6ec46/repro/single_partition.md}{The accompanying derivation} gives the calculation for all \href{https://github.com/Ehsan486/Graphs-Recover-Mode/blob/355b0a408aa00c28cf8d509a338fac8b36a6ec46/repro/results/single_partition.csv}{nine layout and background combinations}.

\subsection{Held-out audits of fitted predictors}

We train gradient-boosted tree regressors \citep{xgb2016} on Concrete Compressive Strength (1,030 rows and 8 features) \citep{concrete}, Airfoil Self-Noise (1,503 and 5) \citep{airfoil}, Appliances Energy Prediction (19,735 and 25 after filtering) \citep{appliances}, and the hourly Bike Sharing data (17,379 and 11 after filtering) \citep{bike}. We hold out complete concrete mixtures, identified by their seven ingredient quantities, and complete airfoil configurations, identified by angle, chord length and free-stream velocity. We split the two time series in chronological order. For Appliances we omit the timestamp and the two random columns. For Bike Sharing we omit the date, row index, season, and both components of the target count, and retain calendar variables available at prediction time.

We reserve approximately 60\% for training and divide the rest evenly between discovery and audit, keeping each concrete mixture or airfoil configuration within one split. We use seeds 11, 22 and 33 for the grouped splits and model training. The chronological splits stay fixed across seeds. Each booster has 250 trees of depth four, a learning rate of 0.05, an 85\% row subsample and a 90\% column subsample. We report $R^2$ on the audit rows so that the reader can judge the predictive quality of the model being explained.

We rank pairs using built-in TreeSHAP values and interactions from at most 512 discovery rows. TreeSHAP uses tree-path coverage for this game, so the product-law identity does not apply to these attributions. For confirmation we draw 1,024 rectangles per pair. We scale each feature by its training standard deviation and compute the Euclidean distance from each discovery row to its nearest training row. The 90th percentile of these distances sets the cutoff. The gate admits a rectangle only if every corner falls within that distance of a training row. For Bike Sharing, a stricter gate also requires each corner to satisfy the working-day rule. A date is a working day if it is neither a weekend nor a holiday.

All three policies count draws with repeated levels. We also record how many admitted rectangles vary both coordinates. We report decisions at $\tau=0.10$ times the standard deviation of discovery predictions and examine sensitivity at 0.05 and 0.20. The real datasets lack ground-truth labels for functional edges. We therefore measure how many edges each screen retains from the full audit of the same model under the same gate and thresholds.

\subsection{A classifier with 64 features}

We used the 1,797 digit images distributed with scikit-learn, which come from the test portion of the University of California, Irvine (UCI) Optical Recognition of Handwritten Digits dataset \citep{digits}. For each seed we stratified the images into training, discovery and audit sets of 1,078, 359 and 360. We divided the 64 pixel-block intensities by 16 and trained a ten-class network with one hidden layer of 64 rectified linear units, limited-memory Broyden--Fletcher--Goldfarb--Shanno (L-BFGS) optimization and an $L_2$ penalty of 0.1. We audited the predicted probability of digit eight. Independently of the images and training, we drew 96 of the 2,016 pixel pairs uniformly without replacement and used the same pairs for every fit. Each pair received 1,024 probes. We applied the same distance gate, discovery-scaled threshold and prevalence rule used for the regressors, with the correction over all 2,016 pairs.

\subsection{Use of generative artificial intelligence}\label{sec:assistance}

The author used OpenAI Codex, a generative artificial intelligence (AI) tool, to help develop the mathematical arguments, design the experiments, write and run the analysis code, compare the results with archived outputs, and draft and revise the manuscript. The author used Consensus to locate related literature and takes responsibility for the analysis, interpretation and final text.

\section{Results}\label{sec:results}

\subsection{Known structure and rare interactions}

The full audit certified no edges in the 72 additive runs, including those at $\rho=0.9$ (Table~\ref{tab:recovery}). In every run of the strong interaction designs, it recovered all 15 planted pairwise edges or all 25 planted third-order edges, respectively. The recovered components matched the planted partitions in both designs. The magnitude-cosine MoI variant grouped features together even in the additive controls and had low co-assignment scores in the interacting designs. Positive affinities in additive models and the imposed neighborhood size are plausible reasons for these groupings. This comparison did not vary the affinity and partition rules separately. These scores measure recovery of functional interaction blocks. They leave open the descriptive use of MoI to group similar attribution patterns. In the additive controls, this reconstruction falsely grouped 60--160 feature pairs per run. The largest reported group contained 5--15 features.

\begin{table}[tbp]
\caption{Mean recovery of planted edges and modules over 24 runs per row. The full audit produced no false structural edges. The adjusted Rand index (ARI) measures partition agreement. Pair $F_1$ measures agreement on which pairs belong to the same group.}\label{tab:recovery}
\centering\small
\setlength{\tabcolsep}{3pt}
\renewcommand{\arraystretch}{1.16}
\begin{tabular*}{\linewidth}{@{\extracolsep{\fill}}lrrrrrrr@{}}
\toprule
 & & \multicolumn{2}{c}{\auditgroup{Edges}} & \multicolumn{2}{c}{\auditgroup{ARI}} & \multicolumn{2}{c}{\auditgroup{Pair $F_1$}}\\
\cmidrule(lr){3-4}\cmidrule(lr){5-6}\cmidrule(l){7-8}
Design & $\rho$ & Planted & Audited & Audit & MoI & Audit & MoI \\
\midrule
Additive & 0.0 & 0 & 0.00 & 1.00 & 0.00 & 1.00 & 0.00 \\
 & 0.5 & 0 & 0.00 & 1.00 & 0.00 & 1.00 & 0.00 \\
 & 0.9 & 0 & 0.00 & 1.00 & 0.00 & 1.00 & 0.00 \\
\addlinespace[3pt]
Pairwise & 0.0 & 15 & 15.00 & 1.00 & 0.15 & 1.00 & 0.23 \\
 & 0.5 & 15 & 15.00 & 1.00 & 0.11 & 1.00 & 0.20 \\
 & 0.9 & 15 & 15.00 & 1.00 & 0.02 & 1.00 & 0.12 \\
\addlinespace[3pt]
Third order & 0.0 & 25 & 25.00 & 1.00 & 0.10 & 1.00 & 0.20 \\
 & 0.5 & 25 & 25.00 & 1.00 & 0.09 & 1.00 & 0.19 \\
 & 0.9 & 25 & 25.00 & 1.00 & 0.05 & 1.00 & 0.14 \\
\addlinespace[3pt]
Rare third order & 0.0 & 25 & 0.00 & 0.00 & 0.00 & 0.00 & 0.10 \\
 & 0.5 & 25 & 0.00 & 0.00 & 0.00 & 0.00 & 0.10 \\
 & 0.9 & 25 & 0.00 & 0.00 & 0.00 & 0.00 & 0.11 \\
\bottomrule
\end{tabular*}
\end{table}

In the rare design, the exact interaction screen placed all 25 planted edges within its 10\% budget, yet the full audit certified none. We calculated the population response probability for every planted edge at its realized discovery threshold. Write $B_k$ for the indicator that coordinate $k$ exceeds its standard normal 90th percentile. Both independently replaced indicators must switch for the mixed difference to be nonzero, an event with probability $[2(0.1)(0.9)]^2=0.0324$. Conditional on both switches, the contrast magnitude is $|\sum_t a_t(B_{k_t}-0.1)|$, where $a_t$ is the coefficient of a triple containing the pair and $k_t$ is its remaining coordinate. A pair belongs to one or two triples. We enumerated the remaining indicator states, using the bivariate normal upper-tail probability when their Gaussian coordinates share a dependence block.

Across 1,800 planted pair and run combinations (25 pairs, 24 seeds, three correlations), the material-response probabilities ranged from approximately 0.20\% to 0.62\%. All were below $p_0=2\%$. Thus the full audit recovered zero structural edges and correctly returned an empty graph for its prevalence target in every rare-design run. Increasing the probe count narrows Monte Carlo uncertainty about that same target. Studying behavior specifically in a rare context requires changing the query distribution or the practical thresholds.

\subsection{What a smaller audit leaves out}

\begin{figure}[tbp]
\centering\includegraphics[width=.96\linewidth,height=.70\textheight,keepaspectratio]{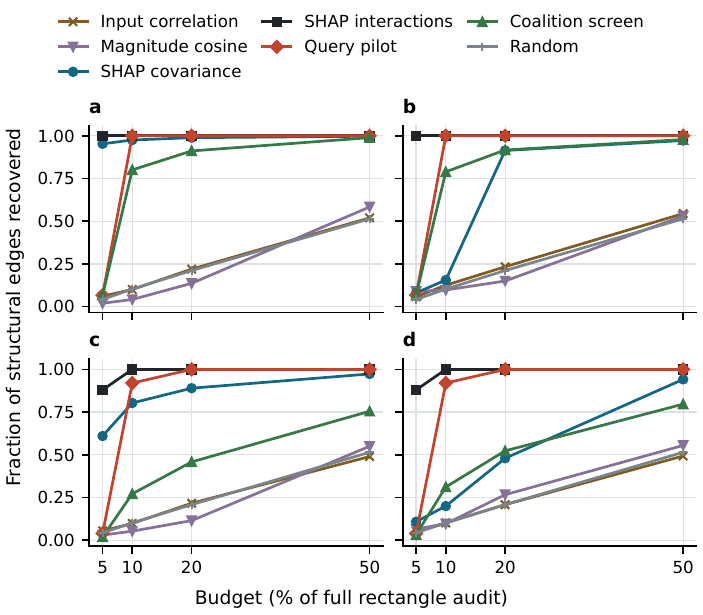}
\caption{Fraction of planted edges recovered at each nominal query budget. Panels \textbf{a} and \textbf{b} show the pairwise design at within-block correlations of 0 and 0.9, respectively. Panels \textbf{c} and \textbf{d} show the third-order design at the same correlations. Each line and marker combination represents one screening method at the original confirmation depth. All budgets include the pilot cost where applicable and use the same prevalence and effect thresholds}\label{fig:budgets}
\end{figure}

At the 10\% query budget, attribution covariance retained nearly all planted pairwise edges with independent evaluation inputs and approximately four-fifths of the third-order edges (Table~\ref{tab:screen}). At $\rho=0.9$, the same screen retained only about one-sixth and one-fifth, respectively. Magnitude cosine was close to the random screen at high dependence. The query pilot recovered all 15 pairwise edges and 23 of 25 third-order edges at that budget in the displayed settings. Once the pilot's cost was deducted, at most 23 pairs could proceed to confirmation, which capped third-order recall at 0.92. The coalition screen retained about 0.79 of pairwise edges and 0.31 of third-order edges at $\rho=0.9$ under the same budget. Exact synthetic Shapley interaction scores recovered all 25 third-order edges. The query pilot can be applied when access is limited to model predictions, and its cost matters at the smallest budgets (Fig.~\ref{fig:budgets}). Edge and module recovery can differ. At $\rho=0.9$ and this budget, the pilot recovered 0.92 of the third-order edges while recovering the planted partition in every seed. The covariance screen recovered 0.20 of those edges and had a mean adjusted Rand index of 0.31. Missing an edge within a connected group can preserve its membership. Missing its only connecting path splits it.

At the nominal 10\% budget, the pilot's ranking placed every planted edge ahead of the nonedges in all 144 strong-design settings. Of its 22,216 rectangles, 10,440 went to screening. Spending the remaining 11,776 on 23 pairs at depth 512 capped third-order recovery at 23 of 25. The identical ranking with 46 pairs at depth 256 recovered all 25 in every run. Uniform allocation gave each pair 51 or 52 probes and also recovered every strong edge. All three allocations recovered all 15 pairwise edges and certified no spurious edge. The 46-pair replay is a retrospective sensitivity analysis on the same configurations. The cost-matched shared-corner screen also recovered every strong edge. Under strong dependence ($\rho=0.9$), ranking signed covariance recovered means of 12.04 of 15 pairwise and 9.46 of 25 third-order edges, compared with 2.33 and 5.00 using its absolute value. Ranking strongly negative covariance highly therefore contributed to the losses observed for that screen.

\begin{table}[tbp]
\caption{Structural edge recall after confirmation at a 10\% query budget. Darker shading indicates higher mean recall on a scale from 0 to 1. Bold marks the highest mean in each column, including ties. The $\pm$ values are half-widths of descriptive 95\% $t$ intervals across 24 seeds. The budget includes pilot screening.}\label{tab:screen}
\centering\small
\setlength{\tabcolsep}{2pt}
\renewcommand{\arraystretch}{1.07}
\begin{tabular*}{\linewidth}{@{\extracolsep{\fill}}lcccc@{}}
\toprule
 & \multicolumn{2}{c}{\auditgroup{Pairwise}} & \multicolumn{2}{c}{\auditgroup{Third order}} \\
\cmidrule(lr){2-3}\cmidrule(l){4-5}
Screen & $\rho=0$ & $\rho=0.9$ & $\rho=0$ & $\rho=0.9$ \\
\midrule
Input correlation & \recallcell{10.0}{\(0.10\pm0.03\)} & \recallcell{12.5}{\(0.12\pm0.04\)} & \recallcell{9.8}{\(0.10\pm0.02\)} & \recallcell{10.2}{\(0.10\pm0.03\)} \\
Magnitude cosine & \recallcell{4.2}{\(0.04\pm0.02\)} & \recallcell{9.7}{\(0.10\pm0.04\)} & \recallcell{5.3}{\(0.05\pm0.02\)} & \recallcell{9.7}{\(0.10\pm0.03\)} \\
SHAP covariance & \recallcell{97.5}{\(0.97\pm0.02\)} & \recallcell{15.6}{\(0.16\pm0.05\)} & \recallcell{80.3}{\(0.80\pm0.03\)} & \recallcell{20.0}{\(0.20\pm0.04\)} \\
SHAP interactions & \recallcell{100.0}{\auditbest{1.00}} & \recallcell{100.0}{\auditbest{1.00}} & \recallcell{100.0}{\auditbest{1.00}} & \recallcell{100.0}{\auditbest{1.00}} \\
Query pilot & \recallcell{100.0}{\auditbest{1.00}} & \recallcell{100.0}{\auditbest{1.00}} & \recallcell{92.0}{0.92} & \recallcell{92.0}{0.92} \\
Coalition screen & \recallcell{80.0}{\(0.80\pm0.04\)} & \recallcell{78.9}{\(0.79\pm0.04\)} & \recallcell{27.2}{\(0.27\pm0.03\)} & \recallcell{31.2}{\(0.31\pm0.03\)} \\
Random & \recallcell{10.3}{\(0.10\pm0.04\)} & \recallcell{10.3}{\(0.10\pm0.04\)} & \recallcell{10.2}{\(0.10\pm0.02\)} & \recallcell{10.2}{\(0.10\pm0.02\)} \\
\bottomrule
\end{tabular*}
\end{table}

\subsection{Certification near the 2\% cutoff}\label{sec:boundaryresults}

With every proposal admitted, the full audit certified a bridge of true prevalence 3\% in 1.27\% of repetitions and a 5\% bridge in 57.89\%, close to the exact binomial predictions of 1.32\% and 57.68\% (Table~\ref{tab:boundary}). At the equal budget, the 5\% bridge was certified in 496/4,096 runs by the 23-pair pilot, 303/4,096 by the 46-pair pilot, and 61/4,096 by uniform allocation. \href{https://github.com/Ehsan486/Graphs-Recover-Mode/blob/355b0a408aa00c28cf8d509a338fac8b36a6ec46/repro/results/boundary.csv}{The simulation archive} gives the full sweep over five shortlist sizes. The paired advantage of the deeper pilot over uniform allocation was 10.62 percentage points (95\% Monte Carlo interval 9.52--11.72, using the 32 independent batch differences). Exact component recovery was 10.86\%, 7.08\% and 1.32\%, respectively. For the same gate at the null boundary, uniform allocation recovered the entire target partition in 90.80\% of runs. This sharp change reflects whether the bridge belongs to the target graph.

\begin{table}[tbp]
\caption{Bridge certification rates over 4,096 runs per row. All rates are percentages. P23 and P46 test 23 and 46 finalists, respectively. Each uses the same 22,216 proposals as uniform allocation. The full audit uses 222,720. All methods adjust for 435 pairs. When prevalence after admission exceeds 2\%, bold marks the highest equal-budget rate in each row, including ties. At or below 2\%, certification is a false positive.}\label{tab:boundary}
\centering\small
\setlength{\tabcolsep}{3pt}
\renewcommand{\arraystretch}{1.16}
\begin{tabular*}{\linewidth}{@{\extracolsep{\fill}}lrrrrrr@{}}
\toprule
 & \multicolumn{2}{c}{\auditgroup{Prevalence}} & \multicolumn{3}{c}{\auditgroup{Equal budget}} & \auditgroup{Reference}\\
\cmidrule(lr){2-3}\cmidrule(lr){4-6}\cmidrule(l){7-7}
Gate & Before & After & P23 & P46 & Uniform & Full \\
\midrule
All & 1.5 & 1.5 & 0.00 & 0.00 & 0.00 & 0.00 \\
 & 2.0 & 2.0 & 0.00 & 0.00 & 0.05 & 0.02 \\
 & 3.0 & 3.0 & 0.17 & \auditbest{0.24} & 0.02 & 1.27 \\
 & 5.0 & 5.0 & \auditbest{12.11} & 7.40 & 1.49 & 57.89 \\
\addlinespace[3pt]
Half & 1.5 & 1.5 & 0.00 & 0.00 & 0.00 & 0.00 \\
 & 5.0 & 5.0 & \auditbest{3.27} & 1.46 & 0.39 & 20.97 \\
\addlinespace[3pt]
Enriched & 1.5 & 3.0 & \auditbest{0.05} & 0.02 & \auditbest{0.05} & 0.51 \\
 & 5.0 & 10.0 & \auditbest{38.94} & 38.38 & 6.13 & 98.97 \\
\addlinespace[3pt]
Tenth & 5.0 & 5.0 & \auditbest{0.07} & 0.00 & 0.05 & 0.88 \\
\bottomrule
\end{tabular*}
\end{table}

At the same total cost the pilots favor different recovery objectives (Table~\ref{tab:pilotoutcomes}). Only 21.00\% of the 5\% bridges reached the deeper confirmation stage, compared with 35.13\% for the broader shortlist. Once selected, the deeper pilot certified the bridge in 57.67\% of runs. Using the 32 paired batch differences, its advantage over the broader pilot was 4.71 percentage points for bridge detection (95\% Monte Carlo interval 3.58 to 5.84) and 3.78 points for exact partition recovery (2.71 to 4.86). The broader pilot recovered slightly more edges overall. The deeper-minus-broader difference in mean recall across the five true edges was $-0.37$ points ($-0.66$ to $-0.09$). Even at full depth a 3\% bridge usually escaped certification, so missing the bridge gives little evidence that the two groups are separate.

\begin{table}[tbp]
\caption{Recovery at equal cost for the ungated 5\% bridge and four strong edges. Values are percentages over 4,096 runs with 22,216 proposals each. Conditional certification uses only runs that selected the bridge. Bold marks the largest observed value for each recovery outcome.}\label{tab:pilotoutcomes}
\centering\small
\setlength{\tabcolsep}{3pt}
\renewcommand{\arraystretch}{1.16}
\begin{tabular*}{\linewidth}{@{\extracolsep{\fill}}lrrr@{}}
\toprule
Measure (\%) & \auditgroup{P23} & \auditgroup{P46} & \auditgroup{Uniform}\\
 & $23\times512$ & $46\times256$ & All pairs \\
\midrule
Bridge selected & 21.00 & 35.13 & 100.00 \\
Conditional certification & 57.67 & 21.06 & 1.49 \\
\midrule
Bridge certified & \auditbest{12.11} & 7.40 & 1.49 \\
Mean edge recall & 80.45 & \auditbest{80.83} & 78.96 \\
Exact partition & \auditbest{10.86} & 7.08 & 1.32 \\
\bottomrule
\end{tabular*}
\end{table}

All 430 background pairs compete for pilot slots at exactly the null boundary in the main experiment. We also calculated bridge detection when their prevalence was lower, keeping the same five qualifying edges, budget and tie rule. For each possible bridge hit count in discovery we averaged over its uniform tie rank and the independent binomial counts of competing pairs, then multiplied its selection probability by the independent confirmation power. At background rates of 2\%, 1\% and 0.5\%, the exact detection probabilities were 12.60\%, 21.82\% and 27.07\% for the deeper pilot and 7.61\%, 10.31\% and 13.91\% for the broader pilot. Crowding near the cutoff reduced both pilots' chances of testing the bridge.

Thinning admissions independently to one half reduced full-audit detection of a 5\% bridge to 20.97\%. Favoring active bridge contexts at the same admission fraction raised the conditional prevalence to 10\% and detection to 98.97\%. The admission fraction alone cannot distinguish a loss of power from a change in prevalence among admitted queries. Across the 16 cells and the primary policies, the largest observed fraction of graphs with any false certification was 132/4,096 (3.22\%). Applying one-sided exact binomial upper limits with tail probability $0.05/112$ to all 16 cells and seven primary policies gave a simultaneous 95\% upper bound of 4.24\% on their largest false-certification probability. Each graph had at least 430 pairs on the null boundary. These frequencies describe the specified simulation. The general guarantee follows from the fixed-family test. For the 23-pair pilot at 5\% ungated prevalence, using the independent shortlist's own family raised detection from 12.11\% to 18.24\% and the fraction of graphs containing a false certification from 0.15\% to 3.56\%.

\subsection{When a correct partition can be certified}\label{sec:topologyresults}
In the five-edge design with a 5\% bridge and no gate, the deeper pilot returned the true partition in 445 of 4,096 runs. Could the two-sided bounds ever establish that partition at this budget? A six-feature component and 24 singletons have $435-\binom{6}{2}=420$ crossing pairs. Each needs at least 484 admissions even at zero hits by \eqref{eq:minimum}. The 203,280 admissions required just for those pairs exceed the entire budget of 22,216 proposals. The recovery frequencies compare a returned graph with known truth. None of the equal-cost allocations could certify that split with the two-sided rule.

In the independent binary observation model, Proposition~\ref{prop:cost} also limits any uniformly valid declaration at the 2\% boundary. With all 420 crossing rates reduced to 1\%, an 80\% probability of declaring the true partition at a uniform error limit of 5\% requires at least $420\,\mathrm{kl}(0.8,0.05)/\mathrm{kl}(0.01,0.02)\approx256{,}688$ expected crossing observations. This calculation concerns a different background rate and a restricted observation model.

In the six-edge comparison of Section~\ref{sec:rewire}, at $n=512$ and $b=0.02$, the probability of recovering the correct partition rose from 56.39\% to 80.23\% when the second weak edge crossed the groups. Moving one edge gained 23.84 percentage points without changing the power for any rate class. The change moves redundancy from within one group to between the groups. This effect size describes these two full-audit layouts. It does not measure the effect of rewiring on pilot selection.

Table~\ref{tab:partitiontest} compares the two full-audit probabilities in \eqref{eq:topology} with single-partition confirmation on the one-route layout. At $b=0.005$, the one-sided graph recovered the partition with probability 99.994\%. The two-sided intervals established it with probability 2.35\%. An individual crossing pair had probability $F_{2048,0.005}(18)=0.991106$ of being excluded. All 420 had to be excluded. Raising this probability to the 420th power gives 0.023466, accounting for almost the entire loss in this setting.

\begin{table}[tbp]
\caption{Probability of recovering or confirming the true one-route partition with 2,048 draws per pair. Recovery uses one-sided positives. The single-partition test must correctly confirm the partition proposed at discovery. The all-pairs intervals must give the true partition in both bounding graphs. Abstentions count as unsuccessful.}\label{tab:partitiontest}
\centering\small
\setlength{\tabcolsep}{3pt}
\renewcommand{\arraystretch}{1.16}
\begin{tabular*}{\linewidth}{@{\extracolsep{\fill}}lrrr@{}}
\toprule
 & \auditgroup{Recovery} & \multicolumn{2}{c}{\auditgroup{Confirmation}}\\
\cmidrule(lr){2-2}\cmidrule(l){3-4}
Background (\%) & One-sided & Single partition & All-pairs intervals \\
\midrule
0.5 & 0.9999438 & 0.9626607 & 0.0234636 \\
1.0 & 0.9999438 & \(1.22\times 10^{-15}\) & \(5.29\times 10^{-197}\) \\
2.0 & 0.9596521 & \(1.83\times 10^{-695}\) & \(1.40\times 10^{-1845}\) \\
\bottomrule
\end{tabular*}
\end{table}

The single-partition test confirmed the true partition with probability 96.27\% by \eqref{eq:singlepower}. A simpler lower bound explains this result. Discovery selected exactly the six qualifying edges with probability 0.969350. Given this event, each of the five tree edges had rate at least 5\%. The probability of passing all tree and crossing tests was therefore at least 0.992784. Their product gives a lower bound above 96.23\%, independent of how discovery chooses among eligible trees. Other discovery graphs also lead to correct declarations.

At $b=0.01$ the single-partition success probability fell to about $1.22\times10^{-15}$. Discovery recovered the correct groups with probability only 0.001409, and each crossing pair passed confirmation with probability 0.936323. Requiring all 420 to pass leaves very little chance of a declaration even after correct discovery. The one-sided recovery probability remained near one. A high recovery rate can therefore coexist with weak evidence for a split even when the analyst tests only one partition.

\subsection{Admissibility on public datasets}

Restricting rectangles to corners near the training data had different effects across datasets (Table~\ref{tab:real}). For Concrete, the median fraction of proposals admitted per pair ranged from 0.21 to 0.42 across fits. The ungated audit certified 20--21 of 28 pairs, and the gated audit certified 9--14. For Airfoil, the gated audit certified 8--10 of 10 pairs. In the three chronological Appliances fits, median admission was 0.07--0.08, and 67--76 pairs had fewer than 50 admitted proposals. Gating reduced the number of certified pairs from 115--145 to 42--63. Applying the gate changes both the distribution of eligible queries and the number of observations available for confirmation. Either can account for an edge that disappears. The effect threshold also matters. Doubling $\tau$ from 0.10 to 0.20 prediction standard deviations reduced the gated counts to 6--8 for Concrete and 14--23 for Appliances.

For Bike Sharing, test $R^2$ ranged from 0.71 to 0.72. The gate retained 5--7 certified pairs per fit, compared with 9--10 without it. In the first fit, the gate admitted 391 of 1,024 proposed hour--temperature rectangles. Of those, 101 exceeded the materiality threshold, giving a simultaneous lower bound of 0.193 on the frequency of a material response among admitted probes. For working-day status and perceived temperature, the lower bound fell from 0.076 without the gate to 0.014 with it, below the decision threshold of 0.02.

Weekday and holiday together determine working-day status in Bike Sharing. Nevertheless, the distance gate certified an hour--working-day interaction in all three fits. In the first fit it admitted 328 rectangles, of which 56 varied both fields. Requiring every corner to obey the calendar rule left 189 admitted rectangles. Each repeated at least one level, so none provided evidence for the edge.

We tested a calendar-consistent block change in an exploratory paired comparison using fresh draws from the same held-out rows. Both contrasts varied hour. For the other side of the rectangle, one changed only workday status and the other changed year, month, weekday, holiday and workday together, drawing each calendar tuple from one observed row. We used identical row draws for the two contrasts, applied both the distance and calendar rules, and included repeated levels in the denominator. We set $M=56$ to cover the 55 coordinate pairs and the additional block contrast. For seeds 11, 22 and 33, the single-field contrast again admitted zero rectangles that varied both hour and workday. For the block contrast, the gate admitted 331, 335 and 340 of 1,024 proposals, with 100, 100 and 114 material responses. The corresponding lower bounds were 0.227, 0.224 and 0.258. The block probes support an hour-by-calendar response of these fitted models. They preserve the chosen calendar relation while holding other fields, including weather, fixed. They cannot isolate the workday effect or establish that every resulting combination is realistic. The fits share the same held-out dates. Fresh Monte Carlo draws address query sampling for this exploratory contrast but provide no independent replication across periods.

We also fixed an absolute effect threshold of 15 rentals per hour and used the same proposals to compare a three-field block (weekday, holiday and workday) with the wider five-field tuple. The original chronological audit contains 3,476 hourly observations from 7 August to 31 December 2012. Year is constant in those rows. We repeated the comparison on the preceding 3,476 hours, from 15 March to 7 August 2012, training on the first 40\% of observations and calibrating on the next 20\%. The windows share a boundary date but no hourly record. With the correction over 55 coordinate pairs and both block contrasts, the simultaneous lower bounds for the smaller block ranged from 0.164 to 0.217 in the original window and 0.365 to 0.398 in the earlier one. The wider block gave 0.240--0.252 and 0.467--0.508. The single workday field had zero admissible changes in all six fits. Changing month was unnecessary for the hour-by-calendar edge at this cutoff. Both windows come from the same system.

Held-out $R^2$ ranged from 0.84 to 0.90 for Concrete and Airfoil. For Appliances, $R^2$ was negative in every fit on the final chronological split. We include Appliances to examine what the audit certifies when both predictive quality and query admission are poor. Its edges describe how the fitted predictor behaves on the chosen queries. They give no independent evidence that the same interactions govern the measured outcome.

At the 20\% audit budget, TreeSHAP interaction screening recovered every edge that the full gated audit certified for Bike Sharing in each fit. For Concrete, the same screen retained six edges per fit, while the full gated audits certified nine to fourteen. In Airfoil the pilot's budget permitted only one full-depth finalist for a reference graph with eight to ten edges. It matched one reference edge in each fit.

\begin{table}[tbp]
\caption{Held-out regression audits at $\tau=0.10$ times the discovery prediction standard deviation. Admit gives the median admission fraction across pairs. Low counts pairs with fewer than 50 admissions in 1,024 draws. Off and On count edges without and with the gate. Bold marks the largest number of gated edges recovered in each row at a 20\% budget, including ties. The screens use attribution covariance, SHAP interactions, a query pilot or a coalition contrast.}\label{tab:real}
\centering\small
\setlength{\tabcolsep}{1.5pt}
\renewcommand{\arraystretch}{1.18}
\begin{tabular*}{\linewidth}{@{\extracolsep{\fill}}lrrrrrrrrrrr@{}}
\toprule
 & & & & \multicolumn{2}{c}{\auditgroup{Probes}} & \multicolumn{2}{c}{\auditgroup{Full audit}} & \multicolumn{4}{c}{\auditgroup{Recovered at 20\%}}\\
\cmidrule(lr){5-6}\cmidrule(lr){7-8}\cmidrule(l){9-12}
Data & Seed & $R^2$ & Pairs & Admit & Low & Off & On & Cov. & SHAP & Pilot & Coal. \\
\midrule
Concrete & 11 & \(0.86\) & 28 & 0.22 & 0 & 20 & 11 & 4 & \auditbest{6} & 4 & 2 \\
 & 22 & \(0.90\) & 28 & 0.42 & 0 & 21 & 14 & 5 & \auditbest{6} & 4 & 3 \\
 & 33 & \(0.85\) & 28 & 0.21 & 0 & 21 & 9 & 3 & \auditbest{6} & 4 & 3 \\
\addlinespace[3pt]
Airfoil & 11 & \(0.85\) & 10 & 0.54 & 0 & 9 & 8 & 1 & \auditbest{2} & 1 & 1 \\
 & 22 & \(0.84\) & 10 & 0.40 & 0 & 10 & 10 & \auditbest{2} & \auditbest{2} & 1 & 1 \\
 & 33 & \(0.87\) & 10 & 0.74 & 0 & 10 & 10 & \auditbest{2} & \auditbest{2} & 1 & 1 \\
\addlinespace[3pt]
Appliances & 11 & \(-3.52\) & 300 & 0.07 & 76 & 135 & 60 & 26 & \auditbest{30} & 28 & 15 \\
 & 22 & \(-2.41\) & 300 & 0.08 & 73 & 115 & 42 & 17 & \auditbest{25} & 20 & 16 \\
 & 33 & \(-3.85\) & 300 & 0.08 & 67 & 145 & 63 & 27 & \auditbest{29} & 25 & 10 \\
\addlinespace[3pt]
Bike & 11 & \(0.72\) & 55 & 0.39 & 0 & 9 & 5 & 4 & \auditbest{5} & \auditbest{5} & 3 \\
 & 22 & \(0.71\) & 55 & 0.38 & 0 & 10 & 6 & 5 & \auditbest{6} & \auditbest{6} & 1 \\
 & 33 & \(0.72\) & 55 & 0.38 & 0 & 10 & 7 & 6 & \auditbest{7} & \auditbest{7} & 3 \\
\bottomrule
\end{tabular*}
\end{table}

\subsection{Which feature pairs can be placed together or apart?}
Table~\ref{tab:modulebounds} reports the two-sided analysis of the full gated audits. For Appliances, even the best sampled pair in each fit had only 153, 159 and 162 admissions, respectively. Excluding a pair required at least 465. Whatever the responses, the possible graph would have been complete. In the first fit the one-sided audit certified 60 edges. The two-sided intervals allocate half as much error probability to the lower tail and gave 58 definite edges. These established common component membership for 210 of 300 pairs. For 152 of these pairs a path established membership without a definite direct edge. The model had test $R^2=-3.52$. These connections describe a predictor that performed poorly on the held-out period.

In Bike, even the graph containing every unresolved pair had three components in each fit. The isolated features were year, which was constant throughout the audit window, and holiday, for which at most one admitted probe per pair and fit changed both features. The 19 pairs established apart in each fit were exactly those involving year or holiday. No separation was established among the other nine features.

The definite edges connected all five Airfoil features in every fit. The lower bounds on the prevalence level for full connectivity were 20.96\%, 28.02\% and 24.35\% in seed order. For Concrete seed 22, the corresponding bound was only 2.159\%. Raising the cutoff from 2\% to 3\% removes the guarantee of connectivity for that fit. Its upper connection level is 9.746\%, so separation remains unresolved. \href{https://github.com/Ehsan486/Graphs-Recover-Mode/blob/355b0a408aa00c28cf8d509a338fac8b36a6ec46/repro/results/connection_levels.csv}{The accompanying data file} gives the lower and upper connection levels for every pair in each fit.

\begin{table}[tbp]
\caption{Component bounds for the gated audit at 2\% prevalence and the primary effect threshold. Below counts pairs with fewer admissions than the minimum $n_{\min}$ in \eqref{eq:minimum}. Open counts unresolved direct edges. Range gives the bounds on the number of components. Bars show the fraction of pairs in the same component, in different components or unresolved, from left to right. Coverage is simultaneous at 95\% within each fit.}\label{tab:modulebounds}
\centering\small
\setlength{\tabcolsep}{1.6pt}
\renewcommand{\arraystretch}{1.2}
\begin{tabular*}{\linewidth}{@{\extracolsep{\fill}}lrrrrrcrrrl@{}}
\toprule
 & & & \multicolumn{3}{c}{\auditgroup{Direct edges}} & \multicolumn{1}{c}{\auditgroup{Groups}} & \multicolumn{4}{c}{\auditgroup{Pair membership}}\\
\cmidrule(lr){4-6}\cmidrule(lr){7-7}\cmidrule(l){8-11}
Data & Seed & Pairs & $n_{\min}$ & Below & Open & Range & \barlabel{TogetherBar}{Same} & \barlabel{ApartBar}{Apart} & \barlabel{OpenBar}{Unsure} & \multicolumn{1}{c}{Shares} \\
\midrule
Concrete & 11 & 28 & 348 & 25 & 17 & 1--3 & 15 & 0 & 13 & \pairbar{3.214286}{0.000000}{2.785714} \\
 & 22 & 28 & 348 & 3 & 11 & 1 & 28 & 0 & 0 & \pairbar{6.000000}{0.000000}{0.000000} \\
 & 33 & 28 & 348 & 24 & 19 & 1--2 & 21 & 0 & 7 & \pairbar{4.500000}{0.000000}{1.500000} \\
\addlinespace[3pt]
Airfoil & 11 & 10 & 297 & 0 & 2 & 1 & 10 & 0 & 0 & \pairbar{6.000000}{0.000000}{0.000000} \\
 & 22 & 10 & 297 & 1 & 0 & 1 & 10 & 0 & 0 & \pairbar{6.000000}{0.000000}{0.000000} \\
 & 33 & 10 & 297 & 0 & 0 & 1 & 10 & 0 & 0 & \pairbar{6.000000}{0.000000}{0.000000} \\
\addlinespace[3pt]
Appliances & 11 & 300 & 465 & 300 & 242 & 1--5 & 210 & 0 & 90 & \pairbar{4.200000}{0.000000}{1.800000} \\
 & 22 & 300 & 465 & 300 & 259 & 1--7 & 171 & 0 & 129 & \pairbar{3.420000}{0.000000}{2.580000} \\
 & 33 & 300 & 465 & 300 & 243 & 1--4 & 231 & 0 & 69 & \pairbar{4.620000}{0.000000}{1.380000} \\
\addlinespace[3pt]
Bike & 11 & 55 & 381 & 21 & 25 & 3--6 & 15 & 19 & 21 & \pairbar{1.636364}{2.072727}{2.290909} \\
 & 22 & 55 & 381 & 25 & 25 & 3--6 & 15 & 19 & 21 & \pairbar{1.636364}{2.072727}{2.290909} \\
 & 33 & 55 & 381 & 21 & 20 & 3--5 & 21 & 19 & 15 & \pairbar{2.290909}{2.072727}{1.636364} \\
\bottomrule
\end{tabular*}
\end{table}

\subsection{Interactions in the neural classifier}

The three neural classifiers achieved held-out ten-class accuracies of 98.3\%, 98.6\% and 98.1\%. Among the same 96 sampled pixel pairs, the ungated audit certified 9, 9 and 11 interactions for the probability of digit eight. The distance gate admitted a median of about 78\% of proposals per pair in each fit and certified 5, 7 and 8 pairs. Both the output link and the hidden layer can contribute to a mixed change in predicted probability. Replacing pixels can distort a digit even when the resulting image lies near a training example. The gate checks that distance and cannot establish whether the image is a valid handwritten character. The remaining 1,920 pairs were outside the audit, leaving full graph recall unknown. Only three of the ten distinct pairs certified by the gated audit across the three fits appeared in all three. Despite high raw admission, 22, 22 and 16 of the 96 pairs had no admitted draw changing both pixels. Conditioning on both pixels changing produced 7, 9 and 11 gated certifications. In Bike the corresponding counts were 8, 6 and 9, compared with 5, 6 and 7 under the primary denominator.

With identical draws but an effect threshold scaled to each output, replacing the probability of eight with its log odds reduced the gated counts from 5, 7 and 8 to 0, 1 and 0. \href{https://github.com/Ehsan486/Graphs-Recover-Mode/blob/355b0a408aa00c28cf8d509a338fac8b36a6ec46/repro/results/digits_scale.csv}{The classifier analysis} also compares probability and log odds for eight versus zero. A nonlinear change of scale can alter a mixed difference even with the class comparison held fixed.

\subsection{Screening versus testing every pair}

Table~\ref{tab:uniform} compares the pilot and uniform allocation against the original full audit at identical query spend. Uniform allocation retained more full-audit edges than the pilot in every Airfoil and Concrete fit. The pilot retained more in every Appliances fit. Selected pairs reuse the full audit's decisions under the pilot. Uniform allocation re-estimates bounds from shorter prefixes of the same draws. For Concrete at seed 22, only the shorter audit certified one of the pairs.

The right-hand columns use a fresh full audit as the reference. The comparison used 1,024 confirmation proposals per finalist. At that depth the ordering persisted across all 12 fits, including a tie in the first Bike fit. On Appliances the pilot matched 23, 19 and 21 fresh-reference edges, compared with 17, 4 and 10 under uniform allocation. Five, one and four pilot decisions, respectively, fell outside that fresh reference. Even two full audits can disagree near the cutoff. Of the 60 edges in the first full Appliances audit at seed 11, 47 recurred under fresh draws. These comparisons measure agreement about the same fitted predictor and empirical query law. The datasets lack structural edge labels.

We then doubled each pilot shortlist and halved confirmation depth to 512 proposals, reusing its discovery ranking and the first 512 confirmation draws on each finalist. The ranking cost, total query spend, gate, correction over all pairs and fresh reference stayed fixed within each fit (Table~\ref{tab:uniform}, Broad column). At Concrete seed 33 the broader pilot matched seven reference edges and uniform allocation matched six. Uniform still matched more at the other two seeds and in every Airfoil fit. Both pilots matched more reference edges than uniform in all three Appliances fits. Broadening the shortlist increased that overlap in two Appliances fits and reduced it in the third.

\begin{table}[tbp]
\caption{Agreement with the full gated audit at a 20\% budget. Ref.\ counts reference edges. Each method reports matches followed by decisions outside the reference in parentheses. Bold marks the largest match count for the fresh reference in each row, including ties. Dataset headings give the common budget and the number of pairs shortlisted for 1,024 draws each (Pilot) or 512 (Broad).}\label{tab:uniform}
\centering\small
\setlength{\tabcolsep}{2pt}
\renewcommand{\arraystretch}{1.16}
\begin{tabular*}{\linewidth}{@{\extracolsep{\fill}}lrrrrrrr@{}}
\toprule
 & \multicolumn{3}{c}{\auditgroup{Original reference}} & \multicolumn{4}{c}{\auditgroup{Fresh reference}} \\
\cmidrule(lr){2-4}\cmidrule(l){5-8}
Seed & Ref. & Pilot & Uniform & Ref. & Pilot & Broad & Uniform \\
\midrule
\multicolumn{8}{@{}l@{}}{\rlap{\makebox[6.4em][l]{\auditgroup{Concrete}}\makebox[9em][l]{5,440 proposals}Pilot size 4\quad Broad size 8}} \\
11 & 11 & 4 (0) & 8 (0) & 11 & 4 (0) & 7 (0) & \auditbest{8} (0) \\
22 & 14 & 4 (0) & 10 (1) & 15 & 4 (0) & 6 (0) & \auditbest{10} (1) \\
33 & 9 & 4 (0) & 6 (0) & 10 & 4 (0) & \auditbest{7} (0) & 6 (0) \\
\addlinespace[4pt]
\multicolumn{8}{@{}l@{}}{\rlap{\makebox[6.4em][l]{\auditgroup{Airfoil}}\makebox[9em][l]{1,504 proposals}Pilot size 1\quad Broad size 2}} \\
11 & 8 & 1 (0) & 8 (0) & 8 & 1 (0) & 2 (0) & \auditbest{8} (0) \\
22 & 10 & 1 (0) & 9 (0) & 10 & 1 (0) & 2 (0) & \auditbest{9} (0) \\
33 & 10 & 1 (0) & 9 (0) & 10 & 1 (0) & 2 (0) & \auditbest{9} (0) \\
\addlinespace[4pt]
\multicolumn{8}{@{}l@{}}{\rlap{\makebox[6.4em][l]{\auditgroup{Appliances}}\makebox[9em][l]{60,480 proposals}Pilot size 45\quad Broad size 90}} \\
11 & 60 & 28 (0) & 17 (0) & 53 & 23 (5) & \auditbest{28} (3) & 17 (0) \\
22 & 42 & 20 (0) & 5 (0) & 47 & \auditbest{19} (1) & 16 (0) & 4 (1) \\
33 & 63 & 25 (0) & 10 (0) & 58 & 21 (4) & \auditbest{27} (2) & 10 (0) \\
\addlinespace[4pt]
\multicolumn{8}{@{}l@{}}{\rlap{\makebox[6.4em][l]{\auditgroup{Bike}}\makebox[9em][l]{10,832 proposals}Pilot size 8\quad Broad size 16}} \\
11 & 5 & 5 (0) & 5 (0) & 5 & \auditbest{5} (0) & \auditbest{5} (0) & \auditbest{5} (0) \\
22 & 6 & 6 (0) & 4 (0) & 6 & \auditbest{6} (0) & 5 (0) & 4 (0) \\
33 & 7 & 7 (0) & 5 (0) & 6 & \auditbest{6} (1) & 5 (0) & 5 (0) \\
\bottomrule
\end{tabular*}
\end{table}

Counts alone can hide changes in edge identity. Across the three primary gated fits, the intersection and union contained 8 and 15 pairs for Concrete, 8 and 10 for Airfoil, 21 and 98 for Appliances, and 5 and 7 for Bike. The Appliances counts therefore reflect substantial turnover. The chronology is shared across its fits, so these overlaps describe the fitted models and their probes on one test period.

\FloatBarrier
\section{Discussion}\label{sec:discussion}

A stable attribution group can have more than one explanation. When the background and evaluation inputs follow the same product law, signed covariance between two attributions measures a weighted sum of the variances of the terms containing both features. With dependent inputs, two features can covary in their attributions even when the model combines their effects additively. Resampling can show how consistently we estimate that covariance, but cannot determine its source. Model queries give a separate check by measuring how often a mixed change is material and how much admissible evidence supports that estimate.

Proposition~\ref{prop:matched} shows why the need for queries can persist even under independence. A distribution of exact credits and predictions can conceal where the responses occur in the input table. Once the analyst can query the model, the design should reflect the intended conclusion. A few well-supported paths can establish a large group. Establishing a split requires evidence about every pair crossing it. Before spending a budget on deeper confirmation of selected pairs, one can check whether the planned proposal counts would permit the desired split even with perfect admission and zero crossing hits. If only one partition matters, the analyst can instead reserve fresh draws for its trees and crossing pairs. The gain depends on whether discovery finds the right groups and whether all the required tests have enough power. In the one-route design with 0.5\% background prevalence, the Bonferroni-adjusted two-sided intervals established the true partition with probability 2.35\%. This probability depends on the interval procedure and the design. Other methods of simultaneous inference may have different power. Conversely, a single-partition test that abstains leaves the analyst without the partial membership guarantees available from the intervals.

Bike Sharing illustrates why the admission rule belongs in the interpretation of an edge. A nearest-neighbor gate can accept an impossible combination or reject a valid one that is absent from the training sample. A gate that admits few rectangles can also leave too little evidence for confirmation. Domain rules, joint constraints, or validated local samplers could give more appropriate criteria. Each choice generally changes the population of queries used to define the interaction. The product-law result describes the unconditional case and supplies no guarantee for the gated population.

The bounds quantify Monte Carlo uncertainty for the trained predictor, the chosen thresholds, and the empirical query distribution or synthetic generator. They do not cover sampling uncertainty in a wider population, changes from retraining, or the validity of an intervention on the real process. Our experiments cover exact synthetic games, boosted-tree regressors and one neural image classifier. For the classifier, we sampled pairs and split at the image level without holding out writers. Numeric distances on calendar codes also depend on the encoding. For instance, an ordinary difference between weekday codes does not wrap around the week. Distance-based admission is consequently specific to the supplied representation.

At equal cost, shortlist size and confirmation depth can change which edges the audit certifies. In the strong synthetic designs, both the broader pilot and uniform testing recovered all planted edges. Around the prevalence boundary, concentrating scarce queries increased power for some qualifying bridges, even though most remained unconfirmed. The preferred depth depends on which errors matter, on the discovery ranking and on usable admission. At a fixed 22,216 proposals and an ungated 5\% response rate, the exact uniform-allocation detection probability is 26.24\% with 15 features, 1.32\% with 30, and 0.024\% with 60. Both the number of draws per pair and the multiplicity correction change with dimension. With the same budget, 24 pilot probes per pair would exhaust the allowance before confirmation at 44 features. Our comparisons therefore do not establish scalability or an end-to-end runtime advantage. The matched comparison varies the position of one weak edge under independent full-audit counts. Comparing equal-cost pilots on these layouts would test whether ranking preserves the advantage of a second route when the two weak edges compete for shortlist places.

\section{Conclusion}

Under a matched product law, the positive covariance graph of exact marginal attributions identifies additive blocks. The same distribution of predictions and credits without input labels can still correspond to different graphs of frequent material effects. A held-out audit can support two kinds of conclusions. When an analyst needs evidence about individual memberships across cutoffs, simultaneous intervals can establish many connections even if the complete partition remains unresolved. When one partition at a fixed cutoff is the goal, fresh tests of a selected forest and its crossing pairs can give a much higher probability of confirming it at the same query budget. The benefit diminished sharply as crossing rates approached the cutoff. Reporting which conclusion was tested is essential to interpreting a recovered group.

\section*{Statements and Declarations}
\paragraph{Data availability.} The five datasets are available from the UCI Machine Learning Repository at the identifiers in the references. For the digits experiment we used the subset bundled with scikit-learn. \href{https://github.com/Ehsan486/Graphs-Recover-Mode/tree/355b0a408aa00c28cf8d509a338fac8b36a6ec46/repro}{The repository} supplies the synthetic generator, download checksums for the four regression archives, and per-run results.
\paragraph{Code availability.} The analysis code, pinned package versions, reproduction commands and archived results are available at \url{https://github.com/Ehsan486/Graphs-Recover-Mode} (\href{https://github.com/Ehsan486/Graphs-Recover-Mode/tree/355b0a408aa00c28cf8d509a338fac8b36a6ec46}{commit \texttt{355b0a4}}). They include the exact attribution example, cutoff simulations, pilot comparisons, component bounds, query limits, topology calculations and single-partition confirmation tests.
\paragraph{Funding.} This work received no funding.
\paragraph{Competing interests.} The author declares no competing interests.
\paragraph{Author contributions.} E.M. conceived the Modules of Influence framework, defined the research questions and directed the development of the audit, the experimental comparisons and the manuscript revisions. E.M. takes responsibility for the analysis and interpretation.
\paragraph{AI usage disclosure.} Section~\ref{sec:assistance} describes the use of OpenAI Codex and Consensus in the research and preparation of the manuscript.
\paragraph{Supplementary information.} \href{https://github.com/Ehsan486/Graphs-Recover-Mode/blob/355b0a408aa00c28cf8d509a338fac8b36a6ec46/repro/README.md}{The results guide} describes the per-run outputs for fitted models and original simulations, the batch counts for the prevalence experiment, the exact calculations for the matched-law example and graph layouts, and the single-partition power derivation and verification code.

\FloatBarrier
\bibliographystyle{abbrvnat}
\bibliography{references}
\end{document}